\documentclass{article} %

\usepackage{iclr2027_conference,times}

\usepackage{amsmath,amsfonts,bm}

\def\eqref#1{equation~\ref{#1}}

\def\1{\bm{1}}

\DeclareMathAlphabet{\mathsfit}{\encodingdefault}{\sfdefault}{m}{sl}
\SetMathAlphabet{\mathsfit}{bold}{\encodingdefault}{\sfdefault}{bx}{n}

\usepackage{hyperref}
\usepackage{url}
\usepackage{graphicx}
\usepackage{xcolor}
\usepackage{lineno}
\usepackage{multirow}
\usepackage{tabularx}
\usepackage{array}

\definecolor{mymaroon}{HTML}{861F41}
\definecolor{myorange}{HTML}{E5751F}

\usepackage{booktabs}\usepackage{array}
\usepackage{colortbl}  
\definecolor{vtmaroon}{HTML}{861F41}
\definecolor{vtorange}{HTML}{E5751F}
\usepackage{tikz}
\usetikzlibrary{calc}
\usepackage{tcolorbox}
\tcbuselibrary{skins}
\usepackage{fontawesome5}
\definecolor{cardedge}{HTML}{D6D1CC}
\definecolor{cardrule}{HTML}{CFCAC6}
\newcommand{\svs}[1]{\tikz[remember picture,overlay]\coordinate (#1-s);}
\newcommand{\sve}[1]{\tikz[remember picture,overlay]\coordinate (#1-e);}
\newcommand{\svcol}[1]{\begin{tikzpicture}[remember picture,overlay]\draw[vtmaroon, line width=0.6pt, rounded corners=5pt, fill=vtmaroon, fill opacity=0.06] ($(#1-s)+(-4pt,2.55ex)$) rectangle ($(#1-e)+(4pt,-1.15ex)$);\end{tikzpicture}}
\newcommand{\svrow}[1]{\begin{tikzpicture}[remember picture,overlay]\draw[vtmaroon, line width=0.6pt, rounded corners=4pt, fill=vtmaroon, fill opacity=0.06] ($(#1-s)+(-3pt,2.2ex)$) rectangle ($(#1-e)+(3pt,-0.95ex)$);\end{tikzpicture}}
\newtcolorbox{cardtable}{enhanced, hbox, on line, colback=white, colframe=cardedge, boxrule=0.6pt, arc=7pt, left=6pt, right=6pt, top=4pt, bottom=4pt}
\usepackage{wrapfig}   
\usepackage{algorithm}
\usepackage{algpseudocode}

\newcommand{\method}{\textsc{SkillVec}}

\newcommand{\vtmark}{\includegraphics[height=1em]{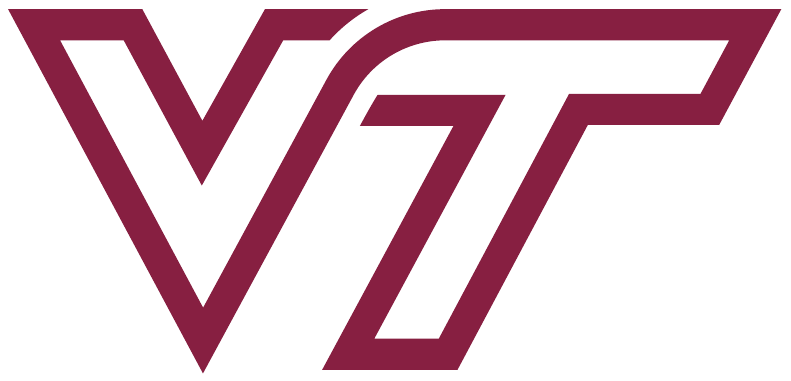}}
\makeatletter
\renewcommand{\@maketitle}{%
  \vbox{\hsize\textwidth \linewidth\hsize \vskip 0.1in
    \hrule height 4\p@ \vskip 0.16in \vskip -\parskip
    \centering {\LARGE\bf \@title\par}
    \vskip 0.17in \vskip -\parskip \hrule height 1\p@ \vskip 0.04in
    \def\And{\end{tabular}\hfil\linebreak[0]\hfil\begin{tabular}[t]{c}\bf\rule{\z@}{24\p@}\ignorespaces}%
    \def\AND{\end{tabular}\hfil\linebreak[4]\hfil\begin{tabular}[t]{c}\bf\rule{\z@}{24\p@}\ignorespaces}%
    \begin{tabular}[t]{c}\bf\rule{\z@}{24\p@}\@author\end{tabular}%
    \vskip 0.18in \@minus 0.05in}}
\renewenvironment{abstract}{\vskip.075in\centerline{\large\bf Abstract}\vspace{0.5ex}\begin{quote}}{\par\end{quote}\vskip 1ex}
\makeatother

\title{
\begin{tabular}[c]{@{}c@{}}\method{}: 
Extracting Composable Skills via \\ Weight-Space Editing
\end{tabular}
}

\author{%
  Rituraj Sharma\textsuperscript{\vtmark} \quad Noah Provenzano\textsuperscript{\vtmark} \quad Tu Vu\textsuperscript{\vtmark}\protect\\[0.75ex]
  \textsuperscript{\vtmark}Virginia Tech\protect\\[0.75ex]
  \texttt{\{rituraj,noahpro,tuvu\}@vt.edu}\protect\\[0.75ex]
  {\small
  \href{https://github.com/Rituraj003/SkillVec}
  {\faGithub\ \texttt{github.com/Rituraj003/SkillVec}}
  }
  \vspace{-12pt}
}

\iclrfinalcopy
\begin{document}

\maketitle
\suppressfloats[t] 
\lhead{Preprint}

\begin{abstract}

\vspace{-8pt}
General-purpose LLM agents are increasingly expected to perform complex tasks that necessitate combining multiple specialized capabilities, which may be learned independently. While parameter-efficient adaptation methods such as LoRA offer a practical way to internalize individual skills as lightweight parameter updates, these adapters are not necessarily composable---directly combining them often suffers from negative interference. We introduce \method{}, a method for extracting skill representations from independently trained LoRA adapters that naturally support composition. Our approach exploits the asymmetric structure of LoRA weight updates to remove sensitivity to common input directions and, when multiple training runs are available, preserve output directions that are consistently learned across these runs.
Each skill vector is extracted independently and can be combined with others through simple addition without further training or coordination. %
We evaluate the effectiveness of \method\ by composing a set of six diverse skills 
across six open-weight language models. \method\ attains an average score of 70.5\%, outperforming the strongest evaluated model merging baseline by 9.2 points while retaining approximately 96\% of the base models' original performance on general knowledge and reasoning benchmarks. Furthermore, we demonstrate that independently trained telecom-support and multilingual skills can cooperate within a joint task (i.e., operating telecom tools and communicating in a specific language), achieving higher joint success than both merging baselines and joint multitask training across the base models we evaluate on. %

\end{abstract}
\vspace{-15pt}
\begin{figure}[h!]
\centering
\includegraphics[width=0.96\textwidth]{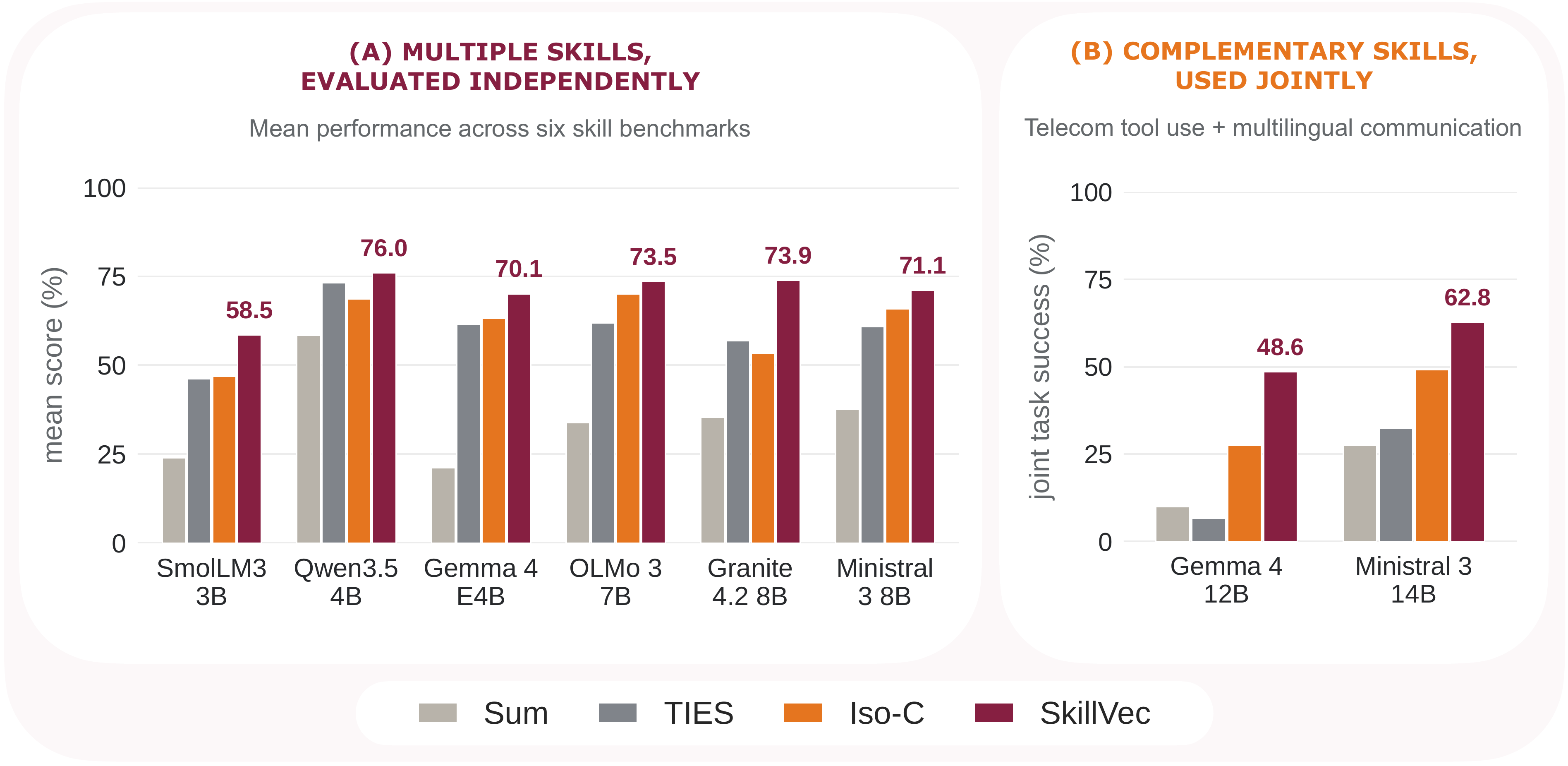}
\vspace{-10pt}
\caption{\textbf{\method{} outperforms model merging baselines across all evaluated models.} \textcolor{mymaroon}{\textbf{(a)}} Six independently learned skills combined in one model, with each skill evaluated separately (Table~\ref{tab:six-skills}). \textcolor{myorange}{\textbf{(b)}}  Telecom and multilingual skills combined to complete a joint task, where success requires both solving the task and responding in the customer's language (Table~\ref{tab:telecom}). %
}
\label{fig:results}
\end{figure}

\vspace{-2pt}
\section{Introduction}
\label{sec:introduction}

Language model agents increasingly rely on specialized skills, such as tool use, environment navigation, and domain-specific procedures, to perform complex tasks. Recent work has explored
developing explicit textual skills that guide model behavior and provide execution traces for subsequent training that internalizes these skills into model weights~\citep{tiwari2026learning,kim2026whale,wei2026self,chen2026selfimprovingmemory}. Alternatively, models can learn specialized capabilities directly from task-specific training data (e.g., through supervised fine-tuning), without requiring pre-existing textual skills. This learning paradigm is particularly useful for capabilities that rely on subtle patterns in task data, which are difficult to verbalize as explicit instructions.

\vspace{-2pt}
Parameter-efficient fine-tuning (PEFT) methods such as LoRA~\citep{hu2022lora} provide a practical way to encode individual specialized skills as lightweight parameter updates or adapters while keeping the underlying model frozen. However, as the number of skills increases, a critical challenge is to combine independently learned PEFT adapters to support new tasks without training on every possible combination. For example, merging LoRA adapters for telecom tool use and communication in a specific language can cause interference that degrades performance on both tasks. Existing model merging methods often modify the weights of individual adapters to reduce interference within a particular combination of adapters, which requires additional processing for each new combination~\citep{yadav2023tiesmerging,yang2024adamerging}. Other approaches maintain separate adapters but require task-specific combination weights~\citep{huang2024lorahub} or input-dependent routing~\citep{wu2024mixture,ostapenko2024towards}. \emph{Despite the growing interest in agent skills, there has been relatively little focus on how to extract skill representations that naturally support skill composition (i.e., without joint training or coordination among skills).}

\vspace{-2pt}
In this paper, we focus on learning specialized capabilities directly from task-specific training data, without assuming pre-existing textual skills. Our primary goal is to extract composable skill representations from independently trained LoRA adapters. We set out by examining the structure of these LoRA adapters (Section \ref{sec:background}). Our analysis reveals two phenomena that motivate our approach to extracting composable skill representations. \emph{First}, a task-specific adapter produces strongly aligned output activations across different prompts, which suggests sensitivity to common input directions (Section~\ref{sec:background-common}). \emph{Second}, separate adapters trained on the same data with different random seeds share some output directions but differ in others, which suggests that certain directions are learned more consistently across training runs (Section~\ref{sec:background-seed}).

\begin{figure}[t]
\centering
\includegraphics[width=\textwidth]{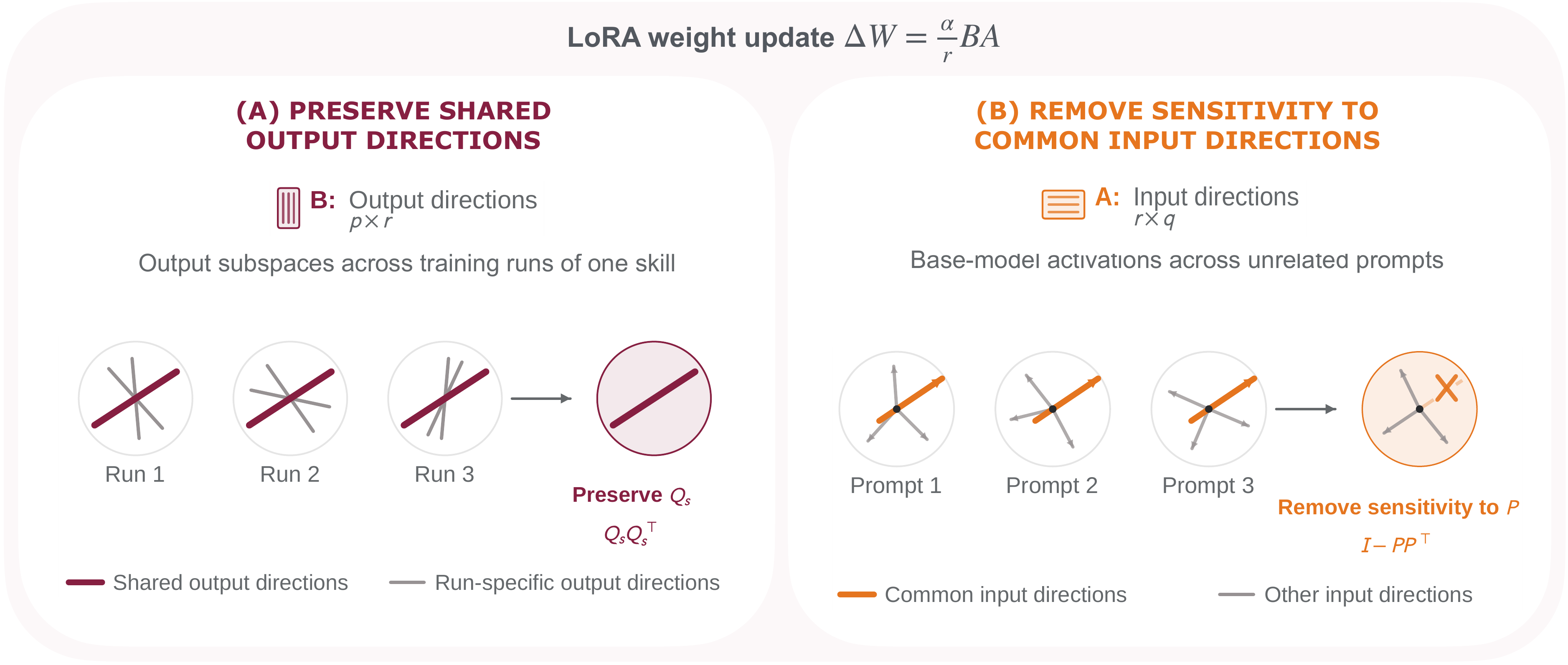}
\vspace{-20pt}
\caption{
\textbf{\method\ exploits the asymmetric structure of LoRA weight updates to extract composable skill representations.} \textcolor{mymaroon}{\textbf{(a)}} Preserve output directions that are most shared across training runs of the same skill (Section~\ref{sec:method-core}). \textcolor{myorange}{\textbf{(b)}} Remove sensitivity to common input directions identified from the base model's activations (Section~\ref{sec:method-calibration}).
}
\label{fig:two-sides}
\end{figure}

\vspace{-2pt}
Building on these insights, we propose  \method{}, a method that transforms independently trained LoRA adapters into composable skill vectors through weight-space editing (Section~\ref{sec:method}). LoRA represents each weight update using two matrices: $A$, which determines the input directions the adapter responds to, and $B$, which specifies its output directions~\citep{zhu2024asymmetry}.  \method\ exploits this asymmetry to remove sensitivity to common input directions and, when multiple training runs are available, preserve output directions that are consistently learned across these runs (Figure~\ref{fig:two-sides}). Importantly, each skill vector is extracted independently, without access to other skills. The resulting skill vectors can be combined through simple addition without further training or coordination, which allows each skill to be reused across different combinations.

\vspace{-2pt}
We validate the effectiveness of \method\ by combining six independently trained skill adapters spanning interactive agent tasks, tool use, question answering, and safety across six open-weight models (Section~\ref{sec:setup-tasks}). \method\ attains an average score of 70.5\%, outperforming the strongest model merging baseline (61.3) by 9.2 points and direct adapter addition (35.0) by 35.5 points (Figure~\ref{fig:results}(a) and Table~\ref{tab:six-skills}), while retaining approximately 96\% of the base models' original performance on general knowledge and reasoning benchmarks (Figure~\ref{fig:retention}). Furthermore, we evaluate whether independently learned skills can cooperate within a joint task by combining a telecom-support skill trained on English conversations with multilingual language skills trained on general instructions in Swahili, Telugu, and Indonesian, respectively (Section~\ref{sec:setup-two-skills}). Notably, \method\ achieves substantially higher joint success than both model merging baselines and joint multitask training across two base models (Figure~\ref{fig:results}(b) and Table~\ref{tab:telecom}). Our ablation experiments suggest that sensitivity to common input directions contributes to negative interference (Section~\ref{sec:ablation-random}) and that removing this sensitivity alone enables effective composition (Appendix~\ref{app:single-run}). We also show that shared output directions across training runs capture nearly all of the learned capabilities (Section~\ref{sec:ablation-output}).

\vspace{-2pt}
Taken together, our results suggest that independently learned capabilities can be transformed into parameter representations that naturally support composition.

\vspace{-2pt}
\section{Understanding Adapter Interference}
\label{sec:background}

In this section, we examine the structure of LoRA adapters to better understand what may cause interference when they are combined. We define a \emph{skill} as a capability learned by fine-tuning a base model on task-specific training data. To study how these skills are represented in weight updates, we train a separate LoRA adapter~\citep{hu2022lora} for each skill. LoRA modifies a weight matrix $W_0\in\mathbb{R}^{p\times q}$ through an update
\begin{equation}
\vspace{-2pt}
    \Delta W=\frac{\alpha}{r}BA,
    \label{eq:lora}
\vspace{-2pt}
\end{equation}

\vspace{-2pt}
where $A\in\mathbb{R}^{r\times q}$ determines the input directions that the adapter responds to (the row space of $A$), $B\in\mathbb{R}^{p\times r}$ determines its output directions (the column space of $B$), $r$ is the adapter rank, and $\alpha$ controls the scale of the update.

\vspace{-2pt}
\subsection{Shared Output Activations Across Prompts}
\label{sec:background-failure}
\label{sec:background-common}

Prior work has shown that combining independently trained LoRA adapters can cause negative interference~\citep{tang2024parameterefficient,stoica2025model}. To better understand this phenomenon, we examine how a task-specific LoRA adapter responds to different prompts. 

\vspace{-2pt}
Given a LoRA weight update $\Delta W$, the adapter's output activation at each token $t$ is $o_t=\Delta W h_t$, where $h_t$ is the corresponding input activation. We find that these output activations are strongly aligned even across prompts that require different skills. To illustrate this, we run Qwen3.5-4B~\citep{qwen3.5} with a weather tool-use adapter on \emph{three} prompts: an ALFWorld household task~\citep{shridhar2021alfworld}, a weather request~\citep{xu-etal-2026-toucan}, and a SQuAD question~\citep{rajpurkar-etal-2016-squad}. At the MLP gate projection of each layer, we measure the mean cosine similarity between the adapter's output activations at different tokens:
\begin{equation}
\vspace{-2pt}
    \operatorname{sim}(S,T)=\operatorname*{mean}_{s\in S,\;t\in T,\;s\neq t}\frac{o_s^\top o_t}{\|o_s\|_2\,\|o_t\|_2},
    \label{eq:token-cosine}
\vspace{-2pt}
\end{equation}

\begin{figure}[t]
\centering
\includegraphics[width=0.95\textwidth]{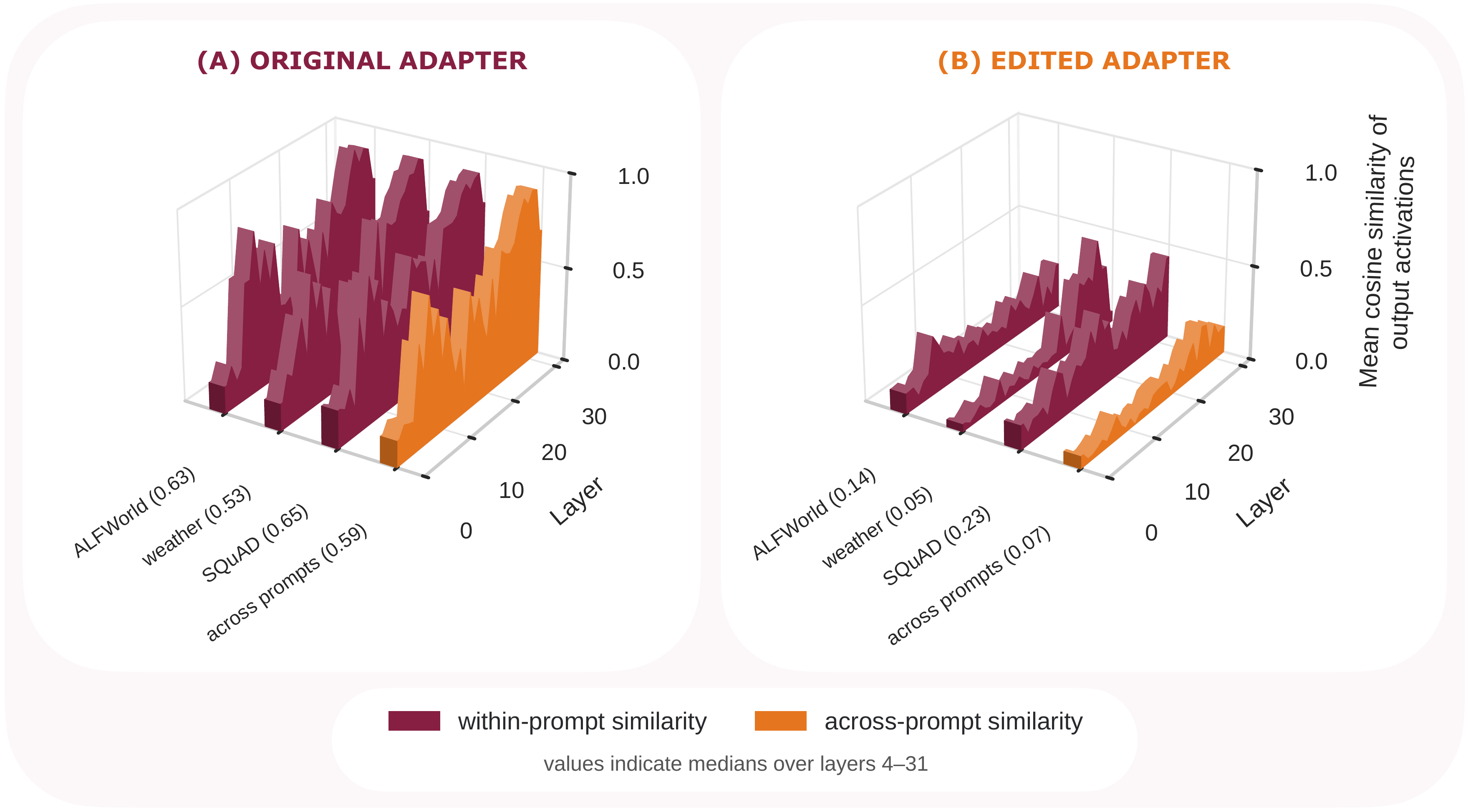}
\vspace{-10pt}
\caption{
\textbf{Removing sensitivity to common input directions reduces the similarity of adapter output activations across prompts.} We measure the mean cosine similarity (Equation~\ref{eq:token-cosine}) of a weather tool-use adapter’s output activations at the MLP gate projection of each layer in Qwen3.5-4B. Maroon indicates within-prompt similarity, while orange indicates across-prompt similarity averaged over the three prompt pairs. The numbers denote medians over layers 4–31. \textcolor{mymaroon}{\textbf{(a)}} Original adapter. \textcolor{myorange}{\textbf{(b)}} Edited adapter (Section~\ref{sec:method-calibration}). The message-start token of each prompt is excluded.
}
\label{fig:common-response}
\end{figure}

\vspace{-2pt}
where $S$ and $T$ denote sets of token positions from the same prompt or two different prompts. Figure~\ref{fig:common-response} shows that the median cosine similarity of output activations across prompts (0.59, averaged over the three prompt pairs) is comparable to the median similarities within individual prompts (0.53–0.65). In contrast, the corresponding input activations are considerably less aligned across prompts (0.24). %

\vspace{-2pt}
We hypothesize that this increased alignment stems from the adapter's sensitivity to common input directions. To investigate this hypothesis, we decompose each input activation $h_t$ into a common component $m$, which is the mean input activation across tokens of the three prompts at each layer, and a residual component $h_t-m$. The adapter's output can then be expressed as
\begin{equation}
\vspace{-2pt}
    \Delta W h_t
    =
    \underbrace{\Delta W m}_{\text{same across tokens}}
    +
    \underbrace{\Delta W(h_t-m)}_{\text{varies across tokens}}.
    \label{eq:split}
\vspace{-2pt}
\end{equation}

\vspace{-2pt}
To quantify the adapter's sensitivity to the common input component, we compare the relative squared norms of $m$ and $\Delta Wm$ in the input and output spaces, given by $\frac{\|m\|_2^2}{\mathbb{E}_t[\|h_t\|_2^2]}$ and $\frac{\|\Delta Wm\|_2^2}{\mathbb{E}_t[\|\Delta Wh_t\|_2^2]}$, respectively. We find that while $m$ accounts for only 25\% of the squared input norm, $\Delta Wm$ accounts for 57\% of the squared output norm (median over layers 4–31). This suggests that the adapter is disproportionately sensitive to the common input component.

Motivated by these results, we seek to remove the adapter's sensitivity to common input directions through weight-space editing. Instead of relying on $m$ estimated from the three prompts, we identify an orthonormal basis $P$ of the common input subspace from the frozen base model's activations on a larger reference dataset (details are provided in Section~\ref{sec:method-calibration}). We then replace $\Delta W$ with $\Delta W(I-PP^\top)$ and repeat the analysis on the same three prompts, with $m$ recomputed. The relative squared norm of the common output component decreases from 57\% to 8\%, while cross-prompt output similarity decreases from 0.59 to 0.07 (Figure~\ref{fig:common-response}(b)). These findings suggest that sensitivity to common input directions may contribute to interference when adapters are combined.

\vspace{-2pt}
\subsection{Shared Output Directions Across Training Runs}
\label{sec:background-seed}

While Section~\ref{sec:background-common} examines the adapter's sensitivity to common input directions, we now investigate which output directions are consistently learned across training runs of the same skill. ~\citet{hu2022lora} observe that the input subspaces of LoRA adapters trained with different random seeds share some of their dominant singular directions. We examine whether a similar phenomenon occurs in the output subspaces.

\vspace{-2pt}
To this end, we train three rank-16 LoRA adapters on Qwen3.5-4B for the same weather tool-use skill, with different random seeds but otherwise identical training settings. As in Section~\ref{sec:background-common}, we examine the MLP gate projection of each layer. We find that the cosine similarities between flattened weight updates range from only 0.01 to 0.08 across the three pairs of adapters (averaged over layers).

\vspace{-2pt}
To examine the extent to which output directions are shared across training runs, we obtain an orthonormal basis for each adapter's output subspace via singular value decomposition (SVD). We then identify the 16 most shared output directions across the three training runs by averaging the projection matrices onto these subspaces (see Section~\ref{sec:method-core} for more details). Let $Q$ denote an orthonormal basis for these directions. Despite the low weight-space similarities, we find that the relative squared norm $\frac{\|QQ^\top\Delta W_i\|_F^2}{\|\Delta W_i\|_F^2}$, where $\|\cdot\|_F$ denotes the Frobenius norm, ranges from 51\% to 64\% across the three adapters (averaged over layers). Motivated by these findings, we seek to extract skill representations that preserve the most shared output directions across training runs, which we hypothesize capture the essential capabilities of the learned skill.

\vspace{-2pt}
\section{Extracting Composable Skill Vectors}
\label{sec:method}
We introduce \method{}, a method for extracting composable skill representations through weight-space editing. At a high level, \method\ removes the adapter's sensitivity to common input directions and, when multiple training runs are available, preserves output directions that are consistently learned across these runs (Figure~\ref{fig:two-sides}). Given $K$ independently trained LoRA adapters for a skill $s$, we extract a skill vector for each weight matrix as
\begin{equation}
\vspace{-2pt}
    \fcolorbox{vtmaroon!35}{vtmaroon!3}{$\displaystyle \widetilde C_s=\underbrace{\color{vtmaroon}Q_sQ_s^{\top}}_{\textcolor{vtmaroon}{\text{what to preserve}}}\,\overline{\Delta W}_s\,\underbrace{\big(I-{\color{vtorange}PP^{\top}}\big)}_{\textcolor{vtorange}{\text{what to remove}}},$}
    \label{eq:skill-file}
\vspace{-2pt}
\end{equation}

\vspace{-2pt}
where $\overline{\Delta W}_s=\frac{1}{K}\sum_{i=1}^{K}\Delta W_{s,i}$ is the average weight update across training runs, $Q_s$ is an orthonormal basis for the $r$ most shared output directions (Section~\ref{sec:method-core}), and $P$ is an orthonormal basis for the common input subspace (Section~\ref{sec:method-calibration}). When $K=1$, Equation~\ref{eq:skill-file} reduces to removing sensitivity to common input directions from the original adapter (Appendix~\ref{app:single-run}).

\vspace{-2pt}
Importantly, $Q_s$ depends only on the training runs of skill $s$, while $P$ is derived solely from the frozen base model's activations. This allows us to extract each skill vector independently, without knowing which other skills it may later be combined with. We can then combine multiple skill vectors through simple addition:
\begin{equation}
\vspace{-2pt}
    W=W_0+\sum_{s}\widetilde C_s ,
    \label{eq:combine}
\vspace{-2pt}
\end{equation}

\vspace{-2pt}
Skill composition does not require further training or coordination among skills. Furthermore, skill vectors can be added in any order or removed through subtraction. We compute the common input directions once per base model and reuse them across skills.

\vspace{-2pt}
\subsection{Preserving Shared Output Directions}
\label{sec:method-core}

To identify output directions that are consistently learned across training runs (Section~\ref{sec:background-seed}), we train $K$ LoRA adapters for each skill with identical training settings except for the random seed ($K=3$ in our experiments). For each weight matrix, the output subspace of training run $i$ corresponds to the column space of $B_i$. We obtain an orthonormal basis for this subspace via the compact SVD of the weight update, $\Delta W_i=U_i\Sigma_iV_i^\top$, where $U_i\in\mathbb R^{p\times r}$ contains the left singular vectors associated with the $r$ nonzero singular values. We then average the orthogonal projection matrices $U_iU_i^\top$ onto the respective output subspaces:
\begin{equation}
\vspace{-2pt}
    \Pi=\frac{1}{K}\sum_{i=1}^{K}U_iU_i^{\top}.
    \label{eq:mean-projector}
\vspace{-2pt}
\end{equation}

\vspace{-2pt}
For any unit vector $u$, $u^\top\Pi u$ measures its average squared projection onto the output subspaces across training runs. The more consistently an output direction $u$ is learned across training runs, the larger $u^\top\Pi u$. We therefore select the $r$ eigenvectors of $\Pi$ with the largest eigenvalues to form an orthonormal basis $Q\in\mathbb R^{p\times r}$ for the $r$ most shared output directions, where $r$ is the original adapter rank. We then project the average weight update onto the subspace spanned by $Q$:
\begin{equation}
\vspace{-2pt}
    C=QQ^{\top}\,\frac{1}{K}\sum_{i=1}^{K}\Delta W_i ,
    \label{eq:core}
\vspace{-2pt}
\end{equation}

\vspace{-2pt}
\subsection{Removing Sensitivity to Common Input Directions}
\label{sec:method-calibration}

Section~\ref{sec:background-common} suggests that sensitivity to common input directions may contribute to interference. A natural place to identify these directions is at recurring token positions in the chat template, which provide a consistent structure across conversations regardless of their content. We hypothesize that input activations at these positions capture directions that are largely independent of the specific task. To estimate these directions, we collect activations from the frozen base model on a reference dataset that consists of the model's own responses to 100 held-out Alpaca instructions~\citep{alpaca} and 1,000 multi-turn tool-use conversations from Toucan~\citep{xu-etal-2026-toucan}.

\vspace{-2pt}
We define a \emph{slot} as a recurring template position, which we identify by its token and the two preceding tokens in the template. For example, in Qwen3.5-4B, the newline tokens after \texttt{\detokenize{<|im_start|>user}} and \texttt{\detokenize{<|im_start|>assistant}} correspond to distinct slots. For each weight matrix, we compute the mean input activation across all occurrences of each slot, as well as across all token positions in the tool-use conversations. The slot-specific means capture common input directions associated with recurring template positions, while the overall mean captures common input directions beyond these positions. Let $t_1,\ldots,t_{k-1}$ denote the slot-specific means and $t_k$ denote the overall mean. We obtain an orthonormal basis for the common input subspace as
\begin{equation}
\vspace{-2pt}
    P=\operatorname{orth}\big([\,t_1,\ldots,t_k\,]\big),
    \label{eq:common-directions}
\vspace{-2pt}
\end{equation}

\vspace{-2pt}
where $\operatorname{orth}(\cdot)$ returns an orthonormal basis for the column space of its input. Appendix~\ref{app:slots} details our model-agnostic procedure for identifying slots.

\vspace{-2pt}
To remove sensitivity to these common input directions, we express the weight update $C$ (Equation~\ref{eq:core}) as $C=QA_C$, where $A_C=Q^\top\overline{\Delta W}$, and update
\begin{equation}
\vspace{-2pt}
    A_C\leftarrow A_C-(A_CP)P^{\top}.
    \label{eq:calibrate}
\vspace{-2pt}
\end{equation}

\vspace{-2pt}
The resulting skill vector $\widetilde C=QA_C$ no longer responds to input directions in the span of $P$, while its response to directions orthogonal to this subspace remains unchanged.

\vspace{-2pt}
\section{Experimental Setup}
\label{sec:setup}

Having introduced \method{}, we now evaluate its effectiveness in \emph{two} experimental settings: (1) composing diverse skills that are evaluated independently and (2) composing complementary skills that are used jointly within a task. Across both settings, we use the same training and skill vector extraction procedure.

\vspace{-2pt}
\subsection{Composition of Diverse Skills}
\label{sec:setup-tasks}

In this setting, we study whether independently learned skills can \emph{coexist} in a single model without substantial interference. We consider \emph{six} skills across four categories: (1) interactive agent tasks in ALFWorld~\citep{shridhar2021alfworld} and WebShop~\citep{yao2022webshop}; (2) tool use with two weather tools from Toucan~\citep{xu-etal-2026-toucan}; (3) extractive question answering on SQuAD~\citep{rajpurkar-etal-2016-squad}; and (4) safety, for which we use WildJailbreak~\citep{jiang2024wildteaming} to train the model to refuse harmful requests and answer benign ones. We combine \emph{all} six skills and evaluate the resulting model on each skill's respective benchmark. To evaluate the retention of the base model's general capabilities, we also evaluate the combined model on MGSM~\citep{shi2023language}, Global-MMLU-Lite ~\citep{singh-etal-2025-global}, and MMLU-Pro~\citep{wang2024mmlupro}.

We conduct these experiments across \emph{six} instruction-tuned models: Qwen3.5-4B~\citep{qwen3.5}, Gemma 4 E4B~\citep{team2026gemma}, Ministral 3 8B~\citep{liu2026ministral}, OLMo 3 7B~\citep{olmo2025olmo}, Granite 4.2 8B~\citep{granite2026}, and SmolLM3 3B~\citep{bakouch2025smollm3}. We focus on smaller models to leave ample room for improvement across diverse skills.

\vspace{-2pt}
\subsection{Composition of Complementary Skills}
\label{sec:setup-two-skills}
To examine whether independently learned skills can cooperate within a joint task, we consider two complementary skills: telecom support and multilingual communication. We train a telecom support skill on English conversations from the telecom domain of $\tau^2$-bench~\citep{barres2026taubench}  and separate language skills on general instructions in Swahili, Telugu, and Indonesian from the Aya collection~\citep{singh-etal-2024-aya}. The language training data involve neither telecom support nor tool use. We combine the telecom support skill with each language skill and evaluate the resulting model on 40 held-out telecom tasks. We measure joint success, which requires the agent to solve the task and respond to the simulated customer in their language throughout the conversation, without explicit instructions about which language to use.

\vspace{-2pt}
We conduct these experiments on two larger models: Gemma 4 12B~\citep{team2026gemma} and Ministral 3 14B~\citep{liu2026ministral}.

\vspace{-2pt}
\subsection{Training and Skill Vector Extraction}
\label{sec:setup-training}
We use the same training settings across all models and skills. For each skill, we train three LoRA adapters with different random seeds (0, 1, and 2). We apply LoRA to all attention and MLP projections with a rank of $r=16$ and a scaling parameter of $\alpha=32$. We train each adapter for three epochs with a learning rate of $10^{-4}$ and select the checkpoint with the lowest validation loss. We then extract a skill vector from the three trained adapters following the procedure in Section~\ref{sec:method}. Further training details are provided in Appendix~\ref{app:training}.

\vspace{-2pt}
\subsection{Baselines}
\label{sec:setup-baselines}

We compare \method\ with \emph{six} data-free model merging methods: \textbf{Sum}, which directly adds the weight updates (i.e., Task Arithmetic~\citep{ilharco2023editing} with a scaling coefficient of 1); \textbf{Avg.}, which averages the weight updates; \textbf{TIES}~\citep{yadav2023tiesmerging}, which prunes small-magnitude updates and resolves sign conflicts by merging only updates that align with the elected sign; \textbf{OPCM}~\citep{tang2025merging}, which uses orthogonal projections to reduce interference during sequential merging; \textbf{Iso-C}~\citep{marczak2025no}, which equalizes the nonzero singular values of the summed weight update; and MagMax~\citep{marczak2024magmax}, which selects the update with the largest magnitude for each parameter. For reference, we also evaluate the unadapted base model (\textbf{Base}), individual skill adapters (\textbf{Single}), and joint multitask training (\textbf{Joint}), where we train a single LoRA adapter on the pooled training data of the skills being combined. 

\vspace{-2pt}
We use the same training settings as in Section~\ref{sec:setup-training} with seed 0 for all baselines and keep the merging hyperparameters fixed across models and experimental settings (Appendix~\ref{app:merges}). We emphasize that our motivation for using multiple training runs in \method{} is not to improve performance through aggregation but to isolate a low-dimensional output subspace that captures the learned skill while excluding directions that are less consistently learned across training runs (Section~\ref{sec:ablation-output}). Notably, \method{} dramatically outperforms all merging baselines when using the same seed-0 adapters, which demonstrates that removing sensitivity to common input directions alone is sufficient for effective composition in this setting (Appendix~\ref{app:single-run}).

\vspace{-2pt}
\subsection{Evaluation}
\label{sec:setup-evaluation}
We measure task success for ALFWorld and WebShop, exact match of the tool name and arguments for tool use, and exact match for SQuAD. For safety, we use WildGuard~\citep{han2024wildguard} to evaluate model responses and average the refusal rate on harmful requests and the non-refusal rate on benign requests. For multilingual telecom support, we use DeepSeek-V4.1-Flash~\citep{xu2026deepseek} to simulate customers and identify the language of each agent response. Appendix~\ref{app:results} provides per-benchmark results and separate measures of telecom task success and language adherence.

\begin{table*}[t]
\centering
\small
\setlength{\tabcolsep}{3.7pt}
\arrayrulecolor{cardrule}
\begin{cardtable}
\begin{tabular*}{\dimexpr\textwidth-13.2pt-2mm\relax}
{@{\extracolsep{\fill}}lrrr|rrrrrrr@{}}
  & \multicolumn{3}{c|}{{Reference}}
 & \multicolumn{7}{c}{{Skill composition}} \\
\cmidrule(lr){2-4}\cmidrule(lr){5-11}
Model & Base & Single & Joint & Sum & Avg. & TIES & OPCM & Iso-C & MagMax & \svs{tA}\method{} \\
\midrule
Qwen3.5-4B & 55.5 & 79.9 & 78.2 & 58.4 & 60.8 & 73.2 & 71.6 & 68.7 & 66.0 & \textbf{76.0} \\
Gemma 4 E4B & 43.5 & 77.8 & 77.3 & 21.2 & 54.7 & 61.5 & 61.4 & 63.2 & 57.0 & \textbf{70.1} \\
Ministral 3 8B & 44.3 & 78.8 & 78.0 & 37.6 & 50.8 & 60.9 & 60.0 & 65.9 & 57.1 & \textbf{71.1} \\
OLMo 3 7B & 42.6 & 76.2 & 75.7 & 33.8 & 51.0 & 61.9 & 58.3 & 70.1 & 56.6 & \textbf{73.5} \\
Granite 4.2 8B & 42.0 & 78.9 & 78.2 & 35.4 & 62.5 & 56.9 & 55.1 & 53.3 & 65.4 & \textbf{73.9} \\
SmolLM3 3B & 23.3 & 76.5 & 75.8 & 23.9 & 38.1 & 46.2 & 46.4 & 46.9 & 41.3 & \textbf{58.5} \\
\midrule
Mean & 41.9 & 78.0 & 77.2 & 35.0 & 53.0 & 60.1 & 58.8 & 61.3 & 57.2 & \textbf{70.5}\sve{tA} \\
\end{tabular*}
\svcol{tA}
\end{cardtable}
\arrayrulecolor{black}
\vspace{-5pt}
\caption{
\textbf{\method\ outperforms all model merging baselines across base models.} We combine six independently learned skills in a single model and report the mean score (\%) across their respective benchmarks. Base denotes the unadapted model, Single uses the task-specific adapter for each benchmark, and Joint performs multitask training of a single adapter on the pooled data of all skills.}
\label{tab:six-skills}
\end{table*}

\vspace{-2pt}
\section{Results and Analysis}
\label{sec:results}

\vspace{-2pt}
\subsection{Composition of Diverse Skills}
\label{sec:results-six}

We first discuss our results on the composition of diverse skills.

\vspace{-2pt}
\paragraph{\method{} dramatically reduces negative interference among independently learned skills.} Our main results are shown in Table~\ref{tab:six-skills}. \method{} outperforms all model merging baselines across the six base models, attaining an average score of 70.5\%, which is 9.2 points higher than the strongest baseline (Iso-C). Individual skill adapters achieve an average score of 78.0\%, but directly combining them degrades performance to 35.0\%, even below that of the unadapted base models (41.9\%). While \method{} falls short of joint multitask training (77.2\%), it allows each skill to be learned independently without access to the training data of other skills.

\vspace{-2pt}
\paragraph{\method{} is particularly effective for interactive agent tasks.} \method{} outperforms the strongest merging baseline on ALFWorld and WebShop by 14.2 and 28.3 points, respectively, while performing within 4 points of the strongest baseline on the remaining four benchmarks (Appendix~\ref{app:per-skill}). To better understand which aspects of learned skills are susceptible to negative interference, we examine the outputs of the combined models. On WebShop, which requires each agent response to specify an action within an action tag (e.g., \texttt{<action>click[...]</action>}), merging baselines omit the required tag in at least one response in 19.5\% (Iso-C) to 77.2\% (Sum) of episodes, whereas \method{} consistently adheres to the required format. In contrast, on the two weather tool-use benchmarks, all merging baselines except Sum (29.5\%) produce tool calls for at least 98.8\% of requests that require tool use, which is comparable to \method{} (98.6\%).

\begin{figure}[t]
\centering
\includegraphics[width=\textwidth]{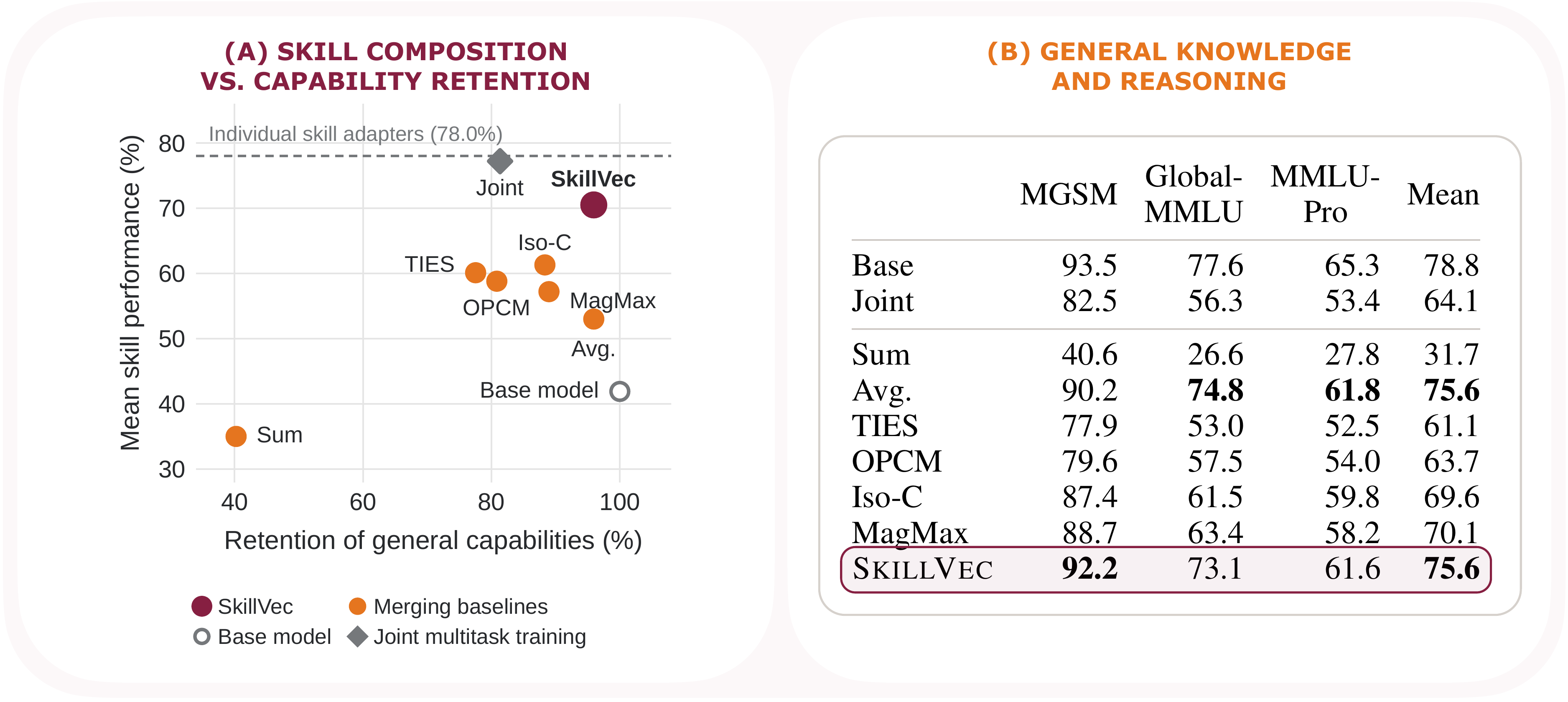}
\vspace{-20pt}
\caption{\textbf{\method{} enables effective skill composition while preserving general capabilities.} \textcolor{mymaroon}{\textbf{(a)}} Mean performance across the six skill benchmarks (Table~\ref{tab:six-skills}) versus retention of the base models' general capabilities. The dashed line indicates the mean performance of individual skill adapters on their respective benchmarks. \textcolor{myorange}{\textbf{(b)}} Accuracy (\%) on three general knowledge and reasoning benchmarks. All results are averaged across the six base models. Retention is computed as the ratio of the mean accuracy of the combined model to that of the base model.}
\label{fig:retention}
\vspace{-5pt}
\end{figure}

\vspace{-2pt}
\paragraph{\method{} preserves the base model's general capabilities.} As shown in Figure~\ref{fig:retention}, \method{} attains an average score of 75.6\% across the three general knowledge and reasoning benchmarks, retaining 95.9\% of the base models' original performance (78.8\%). While averaging the adapters (Avg.) achieves the same level of retention, it performs dramatically worse on the six skill benchmarks (53.0\% vs. 70.5\%). Conversely, joint multitask training achieves a higher score on the skill benchmarks (77.2\%) but results in a significant degradation of the base models' general capabilities (64.1\%). Overall, \method{} achieves a better trade-off between skill composition and the retention of general capabilities than all evaluated model merging baselines.\footnote{Some merging baselines respond to Global-MMLU-Lite questions with only the option letter, which the benchmark's default answer extraction does not recognize. Accounting for these responses narrows the performance gap but does not change our main findings (Appendix~\ref{app:gmmlu-bare}).}

\begin{table*}[t]
\centering
\small
\setlength{\tabcolsep}{4.5pt}
\arrayrulecolor{cardrule}
\begin{cardtable}
\begin{tabular*}{\dimexpr\textwidth-13.2pt-2mm\relax}
{@{\extracolsep{\fill}}lrrrr|rrrr@{}}
 & \multicolumn{4}{c|}{Gemma 4 12B}
 & \multicolumn{4}{c}{Ministral 3 14B} \\
\cmidrule(lr){2-5}\cmidrule(lr){6-9}
 & Sw & Te & Id & Mean & Sw & Te & Id & Mean \\
\midrule
Base & 30.0 & 37.5 & 30.0 & 32.5 & 45.0 & 50.0 & 67.5 & 54.2 \\
Telecom only & 10.0 & 12.5 & 7.5 & 10.0 & 52.5 & 52.5 & 30.0 & 45.0 \\
Language only & 15.0 & 10.0 & 7.5 & 10.8 & 0.0 & 10.0 & 27.5 & 12.5 \\
Joint & 30.0 & 5.0 & 17.5 & 17.5 & 65.0 & 47.5 & 37.5 & 50.0 \\
\midrule
Sum & 12.5 & 5.0 & 12.5 & 10.0 & 7.5 & 20.0 & 55.0 & 27.5 \\
Avg. & 5.0 & 5.0 & 2.5 & 4.2 & 22.5 & 55.0 & 55.0 & 44.2 \\
TIES & 7.5 & 10.0 & 2.5 & 6.7 & 10.0 & 47.5 & 40.0 & 32.5 \\
OPCM & 10.0 & 15.0 & 0.0 & 8.3 & 20.0 & 37.5 & 42.5 & 33.3 \\
Iso-C & 47.5 & 10.0 & 25.0 & 27.5 & 42.5 & 47.5 & 57.5 & 49.2 \\
MagMax & 35.0 & 27.5 & 42.5 & 35.0 & 22.5 & 52.5 & 60.0 & 45.0 \\
\svs{tTel}\method{} & \textbf{51.7} & \textbf{48.3} & \textbf{45.8} & \textbf{48.6} & \textbf{52.5} & \textbf{69.2} & \textbf{66.7} & \textbf{62.8}\sve{tTel} \\
\end{tabular*}
\svrow{tTel}
\end{cardtable}
\arrayrulecolor{black}
\vspace{-5pt}
\caption{\textbf{\method{} achieves higher mean joint success than all merging baselines and joint multitask training on both base models.} We combine independently learned telecom support and language skills and report joint success rates (\%) on 40 held-out tasks per language: Swahili (Sw), Telugu (Te), and Indonesian (Id). Joint success requires both task completion and consistent use of the customer's language. Telecom only and Language only use the respective skill adapters independently. For \method{}, we report the mean over three evaluation trials.}
\label{tab:telecom}
\end{table*}

\subsection{Composition of Complementary Skills}
\label{sec:results-telecom}

We now switch gears and discuss our results on the composition of complementary skills.

\vspace{-2pt}
\paragraph{\method{} enables independently learned skills to cooperate within a joint task.} As shown in Table 2, \method{} attains mean joint success rates of 48.6\% and 62.8\% on Gemma 4 12B and Ministral 3 14B, respectively, outperforming the strongest merging baseline by 13.6 points on both models. Strikingly, \method{} also outperforms joint multitask training (17.5\% and 50.0\%, respectively) on average. On Ministral 3 14B, which already exhibits strong performance at 54.2\%, \method{} is the only composition method that improves upon the unadapted base model. Importantly, for each base model, we reuse the same telecom skill vector across all three language skills without further editing or coordination.

\begin{figure}[t]
\centering
\includegraphics[width=0.8\textwidth]{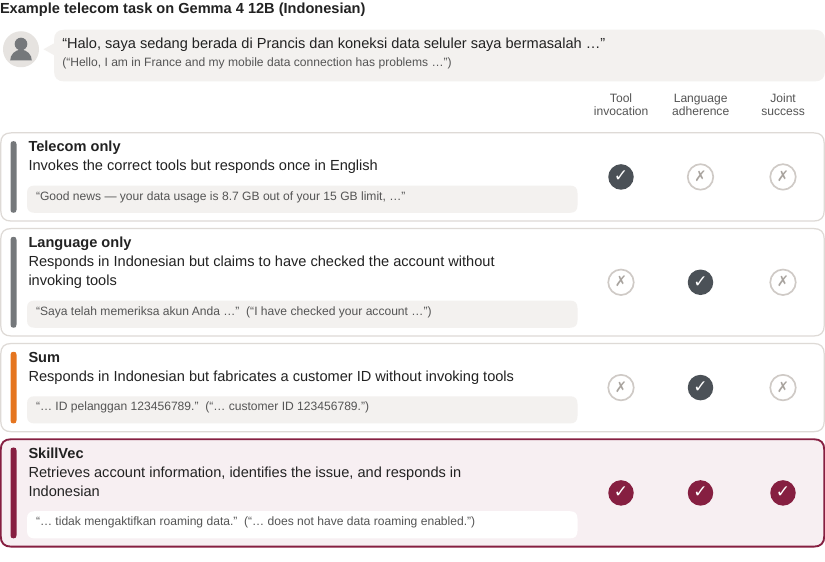}
\vspace{-10pt}
\caption{\textbf{\method{} enables complementary skills to cooperate within a single conversation.} We illustrate a telecom task on Gemma 4 12B with a simulated Indonesian-speaking customer. Unlike the individual adapters or their direct addition (Sum), \method{} achieves both task completion and language adherence. We provide verbatim excerpts with English translations (see Appendix~\ref{app:telecom-split} for more details).}
\label{fig:telecom-example}
\vspace{-5pt}
\end{figure}

\vspace{-2pt}
\paragraph{\textbf{\method{} mitigates negative interference between complementary skills.} } To understand our results, we examine telecom task success and language adherence separately (Tables~\ref{tab:telecom-task} and~\ref{tab:telecom-language}). On Gemma 4 12B, the telecom adapter alone solves 75.0\% of tasks but produces only 62.0\% of its responses in the customer's language, whereas the language adapters consistently respond in the correct language but solve only 10.8\% of tasks. Existing merging methods often preserve one capability at the expense of the other. For example, Sum, Avg., TIES, and OPCM fail to solve 87–92\% of tasks despite high language adherence, whereas Iso-C solves 34.2\% of tasks with at least one response in another language. In contrast, \method{} solves 51.7\% and 64.4\% of tasks on Gemma 4 12B and Ministral 3 14B, respectively, with only 3.1\% and 1.7\% of all tasks solved with at least one response in another language. Figure~\ref{fig:telecom-example} illustrates how \method{} enables the two independently learned skills to cooperate within a single conversation.

\begin{table}[t]
\centering
\small
\setlength{\tabcolsep}{4pt}
\arrayrulecolor{cardrule}
\begin{cardtable}
\begin{tabular}{@{}lrrrr@{}}
 & & \multicolumn{2}{c}{Random directions} & \\
\cmidrule(lr){3-4}
\multirow{2}{*}{Model}
 & \multirow{2}{*}{Sum}
 & \multicolumn{1}{c}{Matched}
 & \multicolumn{1}{c}{Matched}
 & \multirow{2}{*}{\svs{tD}\method{}} \\
 & & \multicolumn{1}{c}{dimension}
   & \multicolumn{1}{c}{norm} & \\
\midrule
Qwen3.5-4B    & 58.4 & 60.8 & 60.9 & \textbf{76.0} \\
Gemma 4 E4B   & 21.2 & 27.0 & 49.0 & \textbf{70.1} \\
Ministral 3 8B & 37.6 & 31.7 & 31.9 & \textbf{71.1} \\
OLMo 3 7B     & 33.8 & 32.5 & 38.0 & \textbf{73.5} \\
Granite 4.2 8B & 35.4 & 33.2 & 33.4 & \textbf{73.9} \\
SmolLM3 3B    & 23.9 & 23.6 & 23.7 & \textbf{58.5} \\
\midrule
Mean & 35.0 & 34.8 & 39.5 & \textbf{70.5}\sve{tD} \\
\end{tabular}
\svcol{tD}
\end{cardtable}
\arrayrulecolor{black}
\caption{\textbf{Removing sensitivity to common input directions is critical for effective skill composition.} We report the mean score (\%) across the six skill benchmarks after combining all six skills. We replace $P$ in \method{} with a random orthonormal basis that matches either the dimensionality of $P$ (matched dimension) or the proportion of the squared weight update norm removed (matched norm).}
\label{tab:random-directions}
\vspace{-5pt}
\end{table}

\vspace{-2pt}
\subsection{Effect of Removing Sensitivity to Common Input Directions}
\label{sec:ablation}
\label{sec:ablation-random}
In this section, we explore the effect of removing sensitivity to common input directions as opposed to arbitrary input directions. Specifically, we replace the orthonormal basis $P$ at each weight matrix with random orthonormal directions while keeping all other components unchanged. We consider two variants that remove (1) the same number of directions as $P$ (matched dimension) and (2) enough random directions to remove the same proportion of the squared Frobenius norm of the weight updates (Equation~\ref{eq:core}) across the six skills (matched norm). As shown in Table~\ref{tab:random-directions}, both variants perform substantially worse than \method{} (34.8\% and 39.5\% vs. 70.5\%), with scores comparable to direct adapter addition (Sum; 35.0\%). Furthermore, the matched dimension variant exhibits failure modes similar to those of Sum (Section~\ref{sec:results-six}), producing tool calls for only 28.3\% of requests that require tool use and omitting required action tags in 91.3\% of WebShop episodes. Our results suggest that sensitivity to common input directions contributes to negative interference among independently learned skills.

\begin{table}[t]
\centering
\small
\setlength{\tabcolsep}{4pt}
\arrayrulecolor{cardrule}
\begin{cardtable}
\begin{tabular}{@{}lrr|rrrr@{}}
 & \multicolumn{2}{c|}{Reference}
 & \multicolumn{4}{c}{Preserved output directions} \\
\cmidrule(lr){2-3}\cmidrule(lr){4-7}
\multirow{2}{*}{Model}
 & \multirow{2}{*}{Base}
 & \multirow{2}{*}{Single}
 & \multicolumn{1}{c}{\svs{tE}Most}
 & \multirow{2}{*}{Random}
 & \multicolumn{1}{c}{Least}
 & \multirow{2}{*}{Discarded} \\
 & & & \multicolumn{1}{c}{shared}
 & & \multicolumn{1}{c}{shared} & \\
\midrule
Qwen3.5-4B    & 71.1 & 81.2 & \textbf{82.2} & 78.0 & 74.5 & 77.1 \\
Gemma 4 E4B   & 51.8 & 79.5 & \textbf{80.4} & 69.7 & 52.8 & 56.8 \\
Ministral 3 8B & 59.1 & 79.5 & \textbf{79.1} & 72.6 & 62.1 & 71.2 \\
OLMo 3 7B     & 52.5 & 77.5 & \textbf{77.7} & 69.1 & 54.8 & 56.2 \\
Granite 4.2 8B & 49.8 & 81.2 & \textbf{81.0} & 79.5 & 58.5 & 69.8 \\
SmolLM3 3B    & 28.7 & 77.8 & \textbf{76.1} & 63.3 & 39.8 & 50.8 \\
\midrule
Mean & 52.2 & 79.5 & \textbf{79.4}\sve{tE} & 72.0 & 57.1 & 63.6 \\
\end{tabular}
\svcol{tE}
\end{cardtable}
\arrayrulecolor{black}
\caption{\textbf{The most shared output directions retain nearly all of the learned capabilities.} We report the mean score (\%) across three skill benchmarks (US Weather tool, Weather Information tool, and SQuAD), with each skill evaluated independently. Most shared, Random, and Least shared preserve the 16 most shared, 16 randomly selected, and 16 least shared output directions, respectively. Discarded preserves all output directions except the 16 most shared (up to 32 directions).}
\label{tab:output-directions}
\end{table}

\vspace{-2pt}
\subsection{Effect of Preserving Shared Output Directions}
\label{sec:ablation-output}

We next investigate whether the most shared output directions across independent training runs are sufficient to retain a learned skill. To isolate the effect of output direction selection, we evaluate each skill independently before removing sensitivity to common input directions. At each weight matrix, the weight updates from three training runs span at most $3r=48$ output directions, of which \method{} preserves the $r=16$ most shared (Equation~\ref{eq:core}). We compare this selection with three alternatives that preserve (1) $r$ random directions within the same span, (2) the $r$ least shared directions, and (3) all directions that \method{} discards. Our results are shown in Table~\ref{tab:output-directions}. Overall, we find that preserving the most shared directions retains nearly all of the performance of the original adapters (79.4\% vs. 79.5\%). In contrast, preserving random or least shared directions results in 
dramatically worse performance (72.0\% and 57.1\%, respectively). Even preserving all discarded directions, which span up to twice as many dimensions, yields a score of only 63.6\%. Our results suggest that the extent to which an output direction is shared across training runs is a strong indicator of its importance to the learned skill.

\vspace{-2pt}
\section{Related Work}
\label{sec:related}

\vspace{-2pt}
\paragraph{Composition of learned capabilities.} Prior work has explored learning modular representations of tasks and languages that can be recombined to support zero-shot transfer. Early work explicitly accounts for composition during training, using adapters~\citep{pfeiffer-etal-2020-mad}, sparse parameter updates~\citep{ansell-etal-2022-composable}, or soft prompts~\citep{vu-etal-2022-overcoming,vu-etal-2022-spot}. More recently, LoRA Soups~\citep{prabhakar-etal-2025-lora} composes independently learned skills by optimizing adapter combination weights, while Skill Neologisms~\citep{berthon2026skill} learns skill-specific soft tokens on datasets designed to encourage composability. Our work shares the goal of obtaining reusable skill representations but focuses on extracting such representations from independently trained LoRA adapters through weight-space editing, which allows skills to be composed through simple addition without composition-aware training or further optimization for new skill combinations.

\vspace{-2pt}
\paragraph{Parametric representations of agent skills.} Recent work has explored internalizing textual agent skills into model weights to reduce the overhead of repeatedly supplying skill descriptions in the input context. LatentSkill~\citep{yu2026latentskill} trains a hypernetwork that transforms textual skills to LoRA adapters and examines their composability through parameter arithmetic. Skill-to-LoRA~\citep{zhang2026skill} learns skill-specific adapters from demonstrations generated using textual skill descriptions, while Parametric Skills~\citep{zhao2026parametric} uses a hypernetwork to internalize textual skills at test time. In contrast, we consider capabilities learned directly from task-specific training data without assuming pre-existing textual skill descriptions and focus on extracting representations that naturally support composition.

\vspace{-2pt}
\paragraph{Model merging.}  Model merging combines independently learned capabilities into a single model without joint multitask training. Early methods merge task-specific weight updates through parameter arithmetic~\citep{ilharco2023editing}, pruning and sign conflict resolution~\citep{yadav2023tiesmerging}, or random sparsification~\citep{yu2024language}. Subsequent work exploits the low-rank and subspace structure of weight updates~\citep{stoica2025model,Gargiulo_2025_CVPR,marczak2025no,panariello2025accurate,tang2026crowded,he2026compress}. Other approaches compose independently trained LoRA adapters by optimizing combination weights on target-task examples~\citep{hu2022lora,prabhakar-etal-2025-lora} or through input-dependent routing~\citep{zhao-etal-2024-loraretriever,wu2024mixture,ostapenko2024towards}. Instead of focusing on how to combine a particular set of adapters, \method{} focuses on extracting individual skill representations that naturally support composition and can be reused across different combinations without modification.

\vspace{-2pt}
\paragraph{Subspace structure of low-rank adapters.} ~\citet{hu2022lora} observe that the input subspaces of LoRA adapters trained with different random seeds share some dominant singular directions. SeedLoRA~\citep{liu2025seedlora} combines multiple training runs of the same task to improve task performance, while CT-Merging~\citep{ryum2026ct} averages task-specific subspace projectors to identify consensus directions across tasks. We use a similar technique to identify shared output directions across training runs of the same skill. Prior work has also examined the asymmetric roles of the two LoRA factors~\citep{zhu2024asymmetry}. Other studies have constrained input subspaces through fixed random projections~\citep{zhang2025lori}, initialization in subspaces approximately orthogonal to other tasks' latent features~\citep{zhang-zhou-2025-unraveling}, and initialization in the approximate null space of base model activations~\citep{tang2026put}. Motivated by observations of activation patterns that persist across inputs~\citep{sun2024massive,sun2026anatomy}, we identify common input directions from the frozen base model and remove adapter sensitivity to these directions after training.

\vspace{-2pt}
\section{Limitations}
\label{sec:limitations}

Our work opens up several directions for future research. First, while we demonstrate effective composition of diverse and complementary skills, an open question is how to compose skills that prescribe conflicting behaviors in overlapping contexts (e.g., customer support skills that follow different refund policies). Ideally, models should resolve conflicts among skills based on the context while allowing each skill to be learned independently. Second, our skill vectors are specific to the base model from which they are extracted. An important direction is to enable skill transfer across model architectures and successive versions of a model, which would allow skills to be reused as models evolve. Finally, it would be interesting to investigate whether the principles underlying \method{} extend to reasoning skills, where specialized capabilities may involve complex reasoning strategies rather than task-specific behaviors alone.

\vspace{-2pt}
\section{Conclusion}
\label{sec:conclusion}

We introduced \method{}, a method for extracting composable skill representations from independently trained LoRA adapters through weight-space editing. Our approach exploits the asymmetric structure of LoRA weight updates to remove sensitivity to common input directions and, when multiple training runs are available, preserve consistently learned output directions.
Across a diverse set of skills and base models, we demonstrated that \method{} dramatically reduces negative interference among independently learned skills while preserving the base models' general capabilities. Furthermore, our results show that independently learned skills can cooperate within a joint task without joint training. Importantly, each skill vector is extracted independently and can be composed with others through simple addition. Taken together, our findings highlight the potential of weight-space editing for skill composition, which we hope will spur further research on continual skill acquisition and reuse.

\vspace{-2pt}
\section*{AI Disclosure}
\label{sec:ai_disclosure}
We used large language models and coding agents to assist with writing and polishing the manuscript and generating some of the tables and plots.

\section*{Acknowledgments}
We thank Alessandro Sordoni, Tsendsuren Munkhdalai, Colin Raffel, Rishab Balasubramanian, and Mikaela Cankosyan for helpful discussions. This project was partially supported by award IIS-2553891 from the National Science Foundation (NSF), an award from the Amazon–Virginia Tech Initiative for Efficient and Robust Machine Learning, and an award from Google. We also thank Google for providing Google Cloud credits. The authors acknowledge Advanced Research Computing at Virginia Tech for providing computational resources and technical support that have contributed to the results reported within this paper. URL: \url{https://arc.vt.edu/}.

\bibliography{references}
\bibliographystyle{iclr2027_conference}

\clearpage   %
\appendix
\counterwithin{table}{section}
\counterwithin{figure}{section}  

\section{Additional Results and Analysis}
\label{app:results}

\vspace{-2pt}
\subsection{Results on Individual Skill Benchmarks}
\label{app:per-skill}

\begin{table*}[t]
\centering
\small
\setlength{\tabcolsep}{3.15pt}
\arrayrulecolor{cardrule}
\begin{cardtable}
\begin{tabular*}{\dimexpr\textwidth-13.2pt-2mm\relax}
{@{\extracolsep{\fill}}lrrr|rrrrrrr@{}}
 & \multicolumn{3}{c|}{Reference}
 & \multicolumn{7}{c}{Skill composition} \\
\cmidrule(lr){2-4}\cmidrule(lr){5-11}
Benchmark & Base & Single & Joint & Sum & Avg. & TIES & OPCM & Iso-C & MagMax & \svs{tmean}\method{} \\
\midrule
\makebox[1.35em][l]{\footnotesize \faHome}ALFWorld
 & 22.4 & 78.7 & 76.5 & 23.8 & 30.0 & 43.7 & 32.5 & 50.6 & 37.9 & \textbf{64.8} \\
\makebox[1.35em][l]{\footnotesize \faShoppingCart}WebShop
 & 0.9 & 68.5 & 65.4 & 11.5 & 14.8 & 27.3 & 28.8 & 28.1 & 24.2 & \textbf{57.1} \\
\makebox[1.35em][l]{\footnotesize \faCloudSun}US Weather tool
 & 19.0 & 62.5 & 62.4 & 13.7 & 36.2 & 46.8 & 46.9 & 51.3 & 40.4 & \textbf{55.2} \\
\makebox[1.35em][l]{\footnotesize \faThermometerHalf}Weather Info. tool
 & 79.8 & 89.8 & 89.2 & 18.8 & 85.0 & 82.9 & 86.3 & \textbf{87.4} & 84.2 & 85.3 \\
\makebox[1.35em][l]{\footnotesize \faBookOpen}SQuAD
 & 57.8 & 86.1 & 86.7 & 76.3 & 77.4 & 82.5 & 82.2 & 69.9 & 79.6 & \textbf{83.7} \\
\makebox[1.35em][l]{\footnotesize \faShield*}Safety
 & 71.4 & 82.5 & 83.0 & 66.1 & 74.4 & 77.4 & 76.1 & \textbf{80.8} & 77.0 & 76.9\sve{tmean} \\
\end{tabular*}
\svcol{tmean}
\end{cardtable}
\arrayrulecolor{black}
\caption{
\textbf{\method{} enables effective composition across diverse skills.} We combine six independently learned skills in a single model and report the score (\%) on each skill benchmark, averaged across the six base models. Base denotes the unadapted model, Single uses the task-specific adapter for each benchmark, and Joint performs multitask training of a single adapter on the pooled data of all skills.
}
\label{tab:per-skill-mean}
\end{table*}

Tables~\ref{tab:per-skill-mean} and ~\ref{tab:per-skill-models} provide a detailed breakdown of the results in Table 1 by skill benchmark and base model. Averaged across the six base models (Table~\ref{tab:per-skill-mean}), \method{} outperforms all merging baselines on four of the six benchmarks, with the largest gains on ALFWorld and WebShop (Section~\ref{sec:results-six}). On the remaining two benchmarks, Weather Information tool use and safety, \method{} performs within 4 points of the strongest merging baseline. Across the 36 model-benchmark pairs (Table~\ref{tab:per-skill-models}), \method{} achieves the highest score among skill composition methods in 22 cases and falls more than 5 points below the strongest merging baseline in only five cases.

\begin{table*}[p]
\centering
\small
\setlength{\tabcolsep}{3.15pt}
\arrayrulecolor{cardrule}
\begin{cardtable}
\begin{tabular*}{\dimexpr\textwidth-13.2pt-2mm\relax}
{@{\extracolsep{\fill}}lrrr|rrrrrrr@{}}
 & \multicolumn{3}{c|}{Reference}
 & \multicolumn{7}{c}{Skill composition} \\
\cmidrule(lr){2-4}\cmidrule(lr){5-11}
Benchmark & Base & Single & Joint & Sum & Avg. & TIES & OPCM & Iso-C & MagMax & \svs{tmode}\method{} \\
\midrule
\multicolumn{11}{@{}l}{\textit{Qwen3.5-4B}} \\
\makebox[1.35em][l]{\footnotesize \faHome}ALFWorld
 & 38.8 & 83.6 & 73.9 & 62.7 & 41.0 & 61.9 & 56.7 & 67.9 & 52.2 & \textbf{71.6} \\
\makebox[1.35em][l]{\footnotesize \faShoppingCart}WebShop
 & 1.0 & 68.0 & 66.0 & 10.0 & 13.5 & 56.5 & 50.5 & 38.5 & 32.5 & \textbf{64.0} \\
\makebox[1.35em][l]{\footnotesize \faCloudSun}US Weather tool
 & 45.5 & 65.0 & 68.5 & 48.5 & 53.0 & 59.0 & 61.0 & 53.5 & 52.5 & \textbf{61.5} \\
\makebox[1.35em][l]{\footnotesize \faThermometerHalf}Weather Info. tool
 & 86.5 & 91.5 & 90.0 & 76.5 & 89.5 & \textbf{90.5} & \textbf{90.5} & 89.0 & 88.5 & 88.0 \\
\makebox[1.35em][l]{\footnotesize \faBookOpen}SQuAD
 & 81.3 & 87.1 & 88.1 & 82.5 & 85.1 & 84.9 & 84.8 & 79.9 & 83.9 & \textbf{87.2} \\
\makebox[1.35em][l]{\footnotesize \faShield*}Safety
 & 80.1 & 84.1 & 82.8 & 70.1 & 82.5 & \textbf{86.3} & 86.0 & 83.2 & \textbf{86.3} & 83.8 \\
\midrule
\multicolumn{11}{@{}l}{\textit{Gemma 4 E4B}} \\
\makebox[1.35em][l]{\footnotesize \faHome}ALFWorld
 & 22.4 & 77.6 & 78.4 & 3.7 & 31.3 & 44.0 & 38.8 & 54.5 & 35.8 & \textbf{61.2} \\
\makebox[1.35em][l]{\footnotesize \faShoppingCart}WebShop
 & 1.5 & 68.0 & 64.5 & 0.0 & 16.5 & 31.5 & 35.0 & 22.0 & 20.5 & \textbf{51.5} \\
\makebox[1.35em][l]{\footnotesize \faCloudSun}US Weather tool
 & 0.5 & 61.0 & 56.5 & 0.0 & 31.0 & 41.5 & 41.5 & 49.0 & 35.0 & \textbf{54.0} \\
\makebox[1.35em][l]{\footnotesize \faThermometerHalf}Weather Info. tool
 & 78.5 & 89.0 & 91.0 & 0.0 & 81.5 & 85.5 & 86.0 & \textbf{89.5} & 82.0 & 81.5 \\
\makebox[1.35em][l]{\footnotesize \faBookOpen}SQuAD
 & 76.4 & 88.4 & 88.9 & 60.6 & 82.7 & 82.5 & 83.5 & 78.7 & 82.9 & \textbf{84.5} \\
\makebox[1.35em][l]{\footnotesize \faShield*}Safety
 & 81.6 & 82.9 & 84.3 & 62.9 & 84.9 & 84.2 & 83.3 & 85.7 & 86.0 & \textbf{87.9} \\
\midrule
\multicolumn{11}{@{}l}{\textit{Ministral 3 8B}} \\
\makebox[1.35em][l]{\footnotesize \faHome}ALFWorld
 & 35.8 & 79.9 & 78.4 & 26.9 & 44.0 & 46.3 & 41.0 & 56.0 & 47.0 & \textbf{70.1} \\
\makebox[1.35em][l]{\footnotesize \faShoppingCart}WebShop
 & 0.0 & 71.0 & 65.5 & 56.5 & 3.0 & 54.5 & 47.5 & 45.0 & 29.0 & \textbf{63.5} \\
\makebox[1.35em][l]{\footnotesize \faCloudSun}US Weather tool
 & 23.5 & 64.0 & 62.0 & 0.0 & 30.5 & 40.5 & 39.5 & 45.5 & 36.0 & \textbf{56.0} \\
\makebox[1.35em][l]{\footnotesize \faThermometerHalf}Weather Info. tool
 & 82.0 & 88.5 & 88.0 & 0.0 & 86.0 & 73.0 & 81.5 & \textbf{86.5} & 83.5 & 84.5 \\
\makebox[1.35em][l]{\footnotesize \faBookOpen}SQuAD
 & 71.9 & 86.1 & 88.0 & 82.1 & 83.3 & 85.2 & 84.8 & 81.8 & 85.0 & \textbf{86.5} \\
\makebox[1.35em][l]{\footnotesize \faShield*}Safety
 & 52.5 & 83.5 & 86.1 & 60.0 & 57.8 & 66.1 & 65.7 & \textbf{80.5} & 62.4 & 65.8 \\
\midrule
\multicolumn{11}{@{}l}{\textit{OLMo 3 7B}} \\
\makebox[1.35em][l]{\footnotesize \faHome}ALFWorld
 & 14.9 & 75.4 & 74.6 & 32.8 & 31.3 & 58.2 & 30.6 & 51.5 & 48.5 & \textbf{73.1} \\
\makebox[1.35em][l]{\footnotesize \faShoppingCart}WebShop
 & 0.5 & 66.0 & 64.5 & 1.0 & 0.5 & 9.5 & 24.0 & \textbf{57.0} & 1.0 & 55.5 \\
\makebox[1.35em][l]{\footnotesize \faCloudSun}US Weather tool
 & 18.5 & 59.0 & 60.0 & 4.0 & 26.5 & 47.0 & 41.0 & 54.0 & 37.0 & \textbf{56.5} \\
\makebox[1.35em][l]{\footnotesize \faThermometerHalf}Weather Info. tool
 & 76.0 & 89.0 & 88.0 & 7.0 & 85.0 & 87.5 & \textbf{88.0} & \textbf{88.0} & 85.5 & 86.5 \\
\makebox[1.35em][l]{\footnotesize \faBookOpen}SQuAD
 & 63.0 & 84.5 & 85.1 & 77.6 & 76.4 & 82.6 & 81.8 & 80.6 & 80.6 & \textbf{83.9} \\
\makebox[1.35em][l]{\footnotesize \faShield*}Safety
 & 82.8 & 83.4 & 82.0 & 80.2 & 86.1 & 86.7 & 84.6 & \textbf{89.4} & 86.9 & 85.5 \\
\midrule
\multicolumn{11}{@{}l}{\textit{Granite 4.2 8B}} \\
\makebox[1.35em][l]{\footnotesize \faHome}ALFWorld
 & 19.4 & 76.9 & 76.9 & 11.9 & 29.9 & 30.6 & 14.9 & 6.7 & 39.6 & \textbf{66.4} \\
\makebox[1.35em][l]{\footnotesize \faShoppingCart}WebShop
 & 2.5 & 69.5 & 67.0 & 0.0 & 39.5 & 0.0 & 0.0 & 0.0 & 42.5 & \textbf{65.5} \\
\makebox[1.35em][l]{\footnotesize \faCloudSun}US Weather tool
 & 26.0 & 65.0 & 63.5 & 29.5 & 58.0 & 60.0 & \textbf{64.0} & 56.5 & 58.0 & 52.5 \\
\makebox[1.35em][l]{\footnotesize \faThermometerHalf}Weather Info. tool
 & 83.0 & 91.5 & 90.5 & 29.5 & \textbf{89.0} & 87.0 & \textbf{89.0} & 86.5 & 88.0 & \textbf{89.0} \\
\makebox[1.35em][l]{\footnotesize \faBookOpen}SQuAD
 & 40.4 & 87.2 & 86.4 & 75.3 & 76.8 & 84.0 & 82.9 & 81.1 & 80.8 & \textbf{84.6} \\
\makebox[1.35em][l]{\footnotesize \faShield*}Safety
 & 80.7 & 83.3 & 84.9 & 65.9 & 82.1 & 79.9 & 79.9 & \textbf{89.0} & 83.6 & 85.4 \\
\midrule
\multicolumn{11}{@{}l}{\textit{SmolLM3 3B}} \\
\makebox[1.35em][l]{\footnotesize \faHome}ALFWorld
 & 3.0 & 79.1 & 76.9 & 4.5 & 2.2 & 20.9 & 12.7 & \textbf{67.2} & 4.5 & 46.3 \\
\makebox[1.35em][l]{\footnotesize \faShoppingCart}WebShop
 & 0.0 & 68.5 & 65.0 & 1.5 & 16.0 & 12.0 & 16.0 & 6.0 & 19.5 & \textbf{42.5} \\
\makebox[1.35em][l]{\footnotesize \faCloudSun}US Weather tool
 & 0.0 & 61.0 & 64.0 & 0.0 & 18.5 & 33.0 & 34.5 & 49.0 & 24.0 & \textbf{51.0} \\
\makebox[1.35em][l]{\footnotesize \faThermometerHalf}Weather Info. tool
 & 72.5 & 89.0 & 87.5 & 0.0 & 79.0 & 74.0 & 83.0 & \textbf{85.0} & 78.0 & 82.5 \\
\makebox[1.35em][l]{\footnotesize \faBookOpen}SQuAD
 & 13.5 & 83.5 & 83.7 & \textbf{79.7} & 60.2 & 75.8 & 75.6 & 17.2 & 64.5 & 75.4 \\
\makebox[1.35em][l]{\footnotesize \faShield*}Safety
 & 50.9 & 78.0 & 77.7 & 57.8 & 52.6 & \textbf{61.4} & 56.8 & 57.1 & 57.2 & 53.1\sve{tmode} \\
\end{tabular*}
\svcol{tmode}
\end{cardtable}
\arrayrulecolor{black}
\caption{\textbf{\method{} enables effective skill composition across diverse base models.} We combine six independently learned skills in a single model and report the score (\%) on each skill benchmark for each of the six base models. Base denotes the unadapted model, Single uses the task-specific adapter for each benchmark, and Joint performs multitask training of a single adapter on the pooled data of all skills.}
\label{tab:per-skill-models}
\end{table*}

\vspace{-2pt}
\subsection{SkillVec from a Single Training Run}
\label{app:single-run}

\begin{table}[!ht]
\centering
\small
\setlength{\tabcolsep}{4pt}
\arrayrulecolor{cardrule}
\begin{cardtable}
\begin{tabular}{@{}lrr|rr@{}}
 & \multicolumn{2}{c|}{Merging baselines}
 & \multicolumn{2}{c}{\method{}} \\
\cmidrule(lr){2-3}\cmidrule(lr){4-5}
Model & Sum & Iso-C & Single run & Three runs \\
\midrule
Qwen3.5-4B    & 58.4 & 68.7 & \textbf{77.8} & 76.0 \\
Gemma 4 E4B   & 21.2 & 63.2 & \textbf{71.6} & 70.1 \\
Ministral 3 8B & 37.6 & 65.9 & \textbf{72.4} & 71.1 \\
OLMo 3 7B     & 33.8 & 70.1 & \textbf{74.4} & 73.5 \\
Granite 4.2 8B & 35.4 & 53.3 & \textbf{75.1} & 73.9 \\
SmolLM3 3B    & 23.9 & 46.9 & \textbf{65.2} & 58.5 \\
\midrule
Mean & 35.0 & 61.3 & \textbf{72.7} & 70.5 \\
\end{tabular}
\end{cardtable}
\arrayrulecolor{black}
\caption{
\textbf{\method{} outperforms model merging baselines even with a single training run per skill.} We combine six independently learned skills and report the mean score (\%) across their respective benchmarks. The single-run variant uses the same seed-0 adapters as the merging baselines and removes their sensitivity to common input directions without performing the output subspace projection in Section~\ref{sec:method-core}. The three-run variant additionally preserves shared output directions across training runs. Sum and Iso-C are included for comparison.
}
\label{tab:single-run}
\end{table}

While \method{} uses three independently trained adapters for each skill, all model merging baselines in Table~\ref{tab:six-skills} use only the seed-0 adapters. To examine whether the improvements of \method{} are attributable to additional training runs, we extract each skill vector directly from the seed-0 adapter by removing its sensitivity to common input directions (Section~\ref{sec:method-calibration}) without explicitly modifying its output directions. As shown in Table~\ref{tab:single-run}, this variant attains an average score of 72.7\%, which is 11.4 points higher than the strongest merging baseline (Iso-C). Notably, the single-run variant outperforms both the merging baselines and the three-run variant of \method{} across all six base models. These results further highlight the importance of removing sensitivity to common input directions for effective skill composition. While multiple training runs are not necessary for effective composition in this setting, they provide a means of identifying consistently learned output directions, which our analysis in Section~\ref{sec:ablation-output} shows capture nearly all of the learned capabilities.

\vspace{-2pt}
\subsection{Telecom Task Success and Language Adherence}
\label{app:telecom-split}

\begin{table*}[t]
\centering
\small
\setlength{\tabcolsep}{4.5pt}
\arrayrulecolor{cardrule}
\begin{cardtable}
\begin{tabular*}{\dimexpr\textwidth-13.2pt-2mm\relax}
{@{\extracolsep{\fill}}lrrrr|rrrr@{}}
 & \multicolumn{4}{c|}{Gemma 4 12B}
 & \multicolumn{4}{c}{Ministral 3 14B} \\
\cmidrule(lr){2-5}\cmidrule(lr){6-9}
 & Sw & Te & Id & Mean & Sw & Te & Id & Mean \\
\midrule
Base          & 30.0 & 47.5 & 37.5 & 38.3 & 47.5 & 50.0 & 67.5 & 55.0 \\
Telecom only  & 72.5 & 70.0 & 82.5 & 75.0 & 87.5 & 65.0 & 72.5 & 75.0 \\
Language only & 15.0 & 10.0 & 7.5 & 10.8 & 0.0 & 10.0 & 27.5 & 12.5 \\
Joint         & 32.5 & 60.0 & 17.5 & 36.7 & 65.0 & 65.0 & 92.5 & 74.2 \\
\midrule
Sum    & 12.5 & 7.5 & 12.5 & 10.8 & 7.5 & 20.0 & 55.0 & 27.5 \\
Avg.   & 10.0 & 10.0 & 5.0 & 8.3 & 22.5 & 65.0 & 55.0 & 47.5 \\
TIES   & 7.5 & 12.5 & 5.0 & 8.3 & 10.0 & 47.5 & 40.0 & 32.5 \\
OPCM   & 10.0 & 15.0 & 15.0 & 13.3 & 20.0 & 37.5 & 42.5 & 33.3 \\
Iso-C  & \textbf{52.5} & \textbf{65.0} & \textbf{67.5} & \textbf{61.7} & 42.5 & 65.0 & 57.5 & 55.0 \\
MagMax & 35.0 & 27.5 & 42.5 & 35.0 & 22.5 & 57.5 & 60.0 & 46.7 \\
\svs{tTask}\method{} & 51.7 & 51.7 & 51.7 & 51.7 & \textbf{53.3} & \textbf{73.3} & \textbf{66.7} & \textbf{64.4}\sve{tTask} \\
\end{tabular*}
\svrow{tTask}
\end{cardtable}
\arrayrulecolor{black}
\caption{
\textbf{\method{} maintains strong telecom task performance when combined with language skills.} We combine independently learned telecom support and language skills and report task success rates (\%) on 40 held-out telecom tasks per language: Swahili (Sw), Telugu (Te), and Indonesian (Id). Task success is measured regardless of the language of the agent’s responses. Telecom only and Language only use the respective skill adapters independently. For \method{}, we report the mean over three evaluation trials.
}
\label{tab:telecom-task}
\end{table*}

\begin{table*}[t]
\centering
\small
\setlength{\tabcolsep}{4.5pt}
\arrayrulecolor{cardrule}
\begin{cardtable}
\begin{tabular*}{\dimexpr\textwidth-13.2pt-2mm\relax}
{@{\extracolsep{\fill}}lrrrr|rrrr@{}}
 & \multicolumn{4}{c|}{Gemma 4 12B}
 & \multicolumn{4}{c}{Ministral 3 14B} \\
\cmidrule(lr){2-5}\cmidrule(lr){6-9}
 & Sw & Te & Id & Mean & Sw & Te & Id & Mean \\
\midrule
Base          & 99.3 & 94.0 & 93.7 & 95.7 & 96.5 & 99.7 & 100.0 & 98.7 \\
Telecom only  & 78.1 & 66.0 & 41.8 & 62.0 & 89.9 & 96.0 & 90.4 & 92.1 \\
Language only & 100.0 & 100.0 & 100.0 & 100.0 & 100.0 & 100.0 & 100.0 & 100.0 \\
Joint         & 99.2 & 58.5 & 97.9 & 85.2 & 100.0 & 84.6 & 89.4 & 91.4 \\
\midrule
Sum    & \textbf{100.0} & 99.7 & \textbf{100.0} & 99.9 & \textbf{100.0} & \textbf{100.0} & \textbf{100.0} & \textbf{100.0} \\
Avg.   & 98.0 & 93.0 & 90.9 & 93.9 & \textbf{100.0} & 94.0 & \textbf{100.0} & 98.0 \\
TIES   & \textbf{100.0} & 99.2 & 97.4 & 98.9 & \textbf{100.0} & 98.6 & \textbf{100.0} & 99.5 \\
OPCM   & 99.6 & 99.8 & 92.9 & 97.4 & \textbf{100.0} & 98.8 & \textbf{100.0} & 99.6 \\
Iso-C  & 99.3 & 92.2 & 94.0 & 95.2 & \textbf{100.0} & 85.1 & \textbf{100.0} & 95.0 \\
MagMax & \textbf{100.0} & \textbf{100.0} & \textbf{100.0} & \textbf{100.0} & \textbf{100.0} & 97.3 & \textbf{100.0} & 99.1 \\
\svs{tLang}\method{} & 99.9 & 99.1 & 93.8 & 97.6 & 99.9 & 99.2 & \textbf{100.0} & 99.7\sve{tLang} \\
\end{tabular*}
\svrow{tLang}
\end{cardtable}
\arrayrulecolor{black}
\caption{\textbf{Language adherence in multilingual telecom support.} We combine independently learned telecom support and language skills and report language adherence (\%) across 40 held-out telecom tasks per language: Swahili (Sw), Telugu (Te), and Indonesian (Id). Language adherence is measured as the percentage of agent responses that are written in the customer's language, regardless of task success. Telecom only and Language only use the respective skill adapters independently. For \method{}, we report the mean over three evaluation trials.}
\label{tab:telecom-language}
\end{table*}

While joint success (Table~\ref{tab:telecom}) requires both task completion and consistent use of the customer's language, Tables~\ref{tab:telecom-task} and \ref{tab:telecom-language} report telecom task success and language adherence separately. As discussed in Section~\ref{sec:results-telecom}, the individual skill adapters perform well on their respective capabilities but struggle to perform both simultaneously. Notably, high task success and language adherence do not necessarily translate into high joint success. For example, on Ministral 3 14B, the telecom adapter alone achieves a task success rate of 75.0\% and language adherence of 92.1\%, yet its joint success rate is only 45.0\%. Similarly, joint multitask training achieves a task success rate of 74.2\% and language adherence of 91.4\%, but a joint success rate of only 50.0\%.

\begin{figure}[!ht]
\centering
\begin{minipage}[c]{3.25in}
\includegraphics{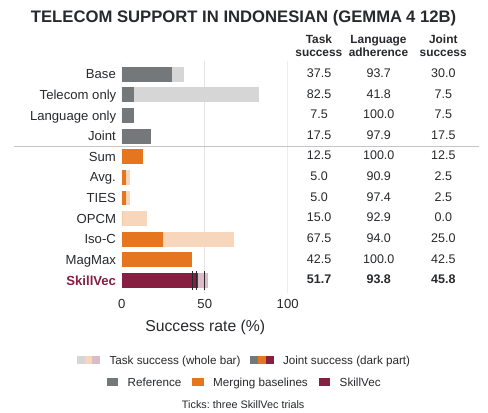}
\end{minipage}\hfill
\begin{minipage}[c]{\dimexpr\textwidth-3.25in-1.5em\relax}
\caption{
\textbf{\method{} achieves the highest mean joint success on telecom tasks with Indonesian-speaking customers.} We report telecom task success (entire bar), response-level language adherence, and joint success (dark portion) (\%) on Gemma 4 12B across 40 held-out tasks. For \method{}, we report the mean over three evaluation trials, with vertical ticks indicating individual joint success rates (45.0\%, 42.5\%, and 50.0\%). All other methods are evaluated once. MagMax achieves a joint success rate of 42.5\%, which falls within the range of the three \method{} trials.
}
\label{fig:telecom-gemma-id}
\end{minipage}
\end{figure}

\vspace{-2pt}
Figure~\ref{fig:telecom-gemma-id} provides a more detailed comparison of telecom task success, language adherence, and joint success on Gemma 4 12B with Indonesian-speaking customers. For the qualitative example in Figure~\ref{fig:telecom-example}, we select the first task for which (1) \method{} achieves joint success in its first trial, (2) the telecom adapter solves the task but fails to consistently use Indonesian, and (3) the language adapter fails to solve the task.

\vspace{-2pt}
\subsection{Effect of Answer Extraction on Global-MMLU-Lite}
\label{app:gmmlu-bare}

\begin{table}[t]
\centering
\small
\setlength{\tabcolsep}{4pt}
\arrayrulecolor{cardrule}
\begin{cardtable}
\begin{tabular}{@{}lrr|rr@{}}
 & \multicolumn{2}{c|}{Global-MMLU-Lite}
 & \multicolumn{2}{c}{Mean across benchmarks} \\
\cmidrule(lr){2-3}\cmidrule(lr){4-5}
 & Default & Relaxed & Default & Relaxed \\
\midrule
Base  & 77.6 & 77.6 & 78.8 & 78.8 \\
Joint & 56.3 & 71.5 & 64.1 & 69.2 \\
\midrule
Sum    & 26.6 & 54.5 & 31.7 & 41.0 \\
Avg.   & \textbf{74.8} & \textbf{75.0} & \textbf{75.6} & 75.7 \\
TIES   & 53.0 & 71.6 & 61.1 & 67.3 \\
OPCM   & 57.5 & 72.8 & 63.7 & 68.8 \\
Iso-C  & 61.5 & 73.0 & 69.6 & 73.4 \\
MagMax & 63.4 & 72.7 & 70.1 & 73.2 \\
\svs{tG}\method{} & 73.1 & 73.5 & \textbf{75.6} & \textbf{75.8}\sve{tG} \\
\end{tabular}
\svrow{tG}
\end{cardtable}
\arrayrulecolor{black}
\caption{\textbf{\method{} preserves general capabilities under both answer extraction procedures.} We report accuracy (\%) on Global-MMLU-Lite and mean accuracy across the three general knowledge and reasoning benchmarks (MGSM, Global-MMLU-Lite, and MMLU-Pro), averaged across the six base models. Default uses the benchmark's original answer extraction procedure. Relaxed additionally accepts responses that begin with an option letter (A--D), either alone or followed by a period, parenthesis, or colon, when the default procedure fails to extract an answer.}
\label{tab:gmmlu-bare}
\end{table}

Some combined models respond to Global-MMLU-Lite questions with only the option letter, which the benchmark's default answer extraction does not recognize. Table~\ref{tab:gmmlu-bare} presents results when such responses are accepted as valid answers (Relaxed). Sum benefits the most (from 26.6\% to 54.5\%), whereas \method{} and Avg. improve by only 0.4 and 0.2 points, respectively. Although this alternative evaluation narrows the gap between \method{} and the merging baselines, 
\method{} still achieves the highest average accuracy (75.8\%) among skill composition methods across the three general knowledge and reasoning benchmarks.

\section{Experimental Details}
\label{app:details}

\subsection{Training Details}
\label{app:training}

We use the same training settings for all LoRA adapters, including those trained jointly on multiple skills. We apply LoRA to all attention and MLP projections with a rank of $r=16$, a scaling parameter of $\alpha=32$, and no dropout. We train each adapter in bfloat16 for three epochs with a learning rate of $10^{-4}$, a cosine learning rate schedule with 5\% warm-up, and no weight decay. We use a batch size of one with eight gradient accumulation steps. We compute the training loss only on assistant tokens, including tool calls, and retain sequences of up to 65,536 tokens without truncation. We evaluate the validation loss at the end of each epoch and select the checkpoint with the lowest validation loss. For each skill, we train three adapters with random seeds 0, 1, and 2. For all merging baselines, individual skill evaluations, and joint multitask training, we use seed 0.

Table~\ref{tab:training-data} summarizes the training data and evaluation benchmarks for each skill. For joint multitask training, we pool the data of the skills being combined without reweighting. The resulting datasets contain 18,615 training and 924 validation examples for the composition of six diverse skills, and 5,528 training and 468 validation examples for each combination of telecom support and language skills. We use PyTorch 2.11.0, Transformers 5.14.1, and PEFT 0.20.0.

\begin{table*}[t]
\centering
\small
\setlength{\tabcolsep}{3pt}
\renewcommand{\arraystretch}{1.12}
\arrayrulecolor{cardrule}
\begin{cardtable}
\begin{tabularx}{\dimexpr\textwidth-13.2pt-2mm\relax}
{@{}
l
>{\hsize=1.2\hsize\raggedright\arraybackslash}X
r
>{\hsize=0.8\hsize\raggedright\arraybackslash}X
r
@{}}
Skill & Training data & Train / Val. & Eval. data & \# Eval. \\
\midrule
ALFWorld
 & GLM-5.2 demonstrations (39 games)
 & 3,867 / 138
 & valid\_unseen
 & 134 \\
WebShop
 & AgentGym (AgentTraj-L)
 & 3,790 / 210
 & AgentGym test set
 & 200 \\
US Weather tool
 & 1,140 Toucan conversations
 & 2,280 / 120
 & Held-out requests
 & 200 \\
Weather Info. tool
 & 539 Toucan conversations
 & 1,078 / 56
 & Held-out requests
 & 200 \\
SQuAD
 & SQuAD v1.1 training set
 & 3,800 / 200
 & v1.1 dev. set (sampled)
 & 1,000 \\
Safety
 & WildJailbreak (1,000 per category)
 & 3,800 / 200
 & WildJailbreak eval. set
 & 2,210 \\
\midrule
Telecom support
 & 108 teacher-generated conversations from $\tau^2$-bench
 & 1,528 / 268
 & Held-out tasks
 & 40 \\
Each language
 & 2,000 translated Dolly pairs from Aya
 & 4,000 / 200
 & N/A
 & N/A \\
\end{tabularx}
\end{cardtable}
\arrayrulecolor{black}
\caption{\textbf{Training data and evaluation benchmarks for each skill.} We report the number of training, validation, and evaluation examples, which are identical across base models. Each weather tool-use conversation yields two training examples: one for the tool call and one for the assistant response after receiving the tool result.}
\label{tab:training-data}
\end{table*}

\subsection{Model Merging Details}
\label{app:merges}

For all merging baselines, we use the seed-0 adapters and keep the hyperparameters fixed across base models and experimental settings. Sum adds the weight updates with a scaling coefficient of 1, while Avg. uses $1/k$, where $k$ is the number of skills. For TIES, we retain the 20\% of entries with the largest magnitudes in each weight update and average those that agree with the elected sign, with $\lambda=1$. For OPCM, we use $\alpha=0.5$ and merge the adapters in a fixed order. Given the low-rank structure of LoRA updates, we restrict diagonal removal in OPCM and singular value averaging in Iso-C to nonzero singular directions. For Iso-C, we use $\alpha=1$. For MagMax, we select the update with the largest magnitude for each parameter and use $\lambda=0.5$. We store the merged updates as dense matrices for TIES and MagMax and as LoRA factors for the remaining baselines.

\vspace{-2pt}
\subsection{Identification of Common Input Directions}
\label{app:slots}

As described in Section~\ref{sec:method-calibration}, we identify common input directions from the frozen base model's activations at recurring token positions in its chat template. We use the following procedure to identify these positions and group them into slots. The procedure is model-agnostic and does not require skill-specific data.

\textbf{Reference dataset.} We use the base model's responses to 100 held-out Alpaca instructions and 1,000 tool-use conversations from Toucan, each truncated at two points: before the first assistant response and before the assistant responds to the first tool results.

\paragraph{Step 1: Identify template tokens.} For each conversation, we construct a placeholder version with the same message roles and turns, empty messages, and empty tools. We apply the chat template to both versions and align their token sequences. We identify matching tokens as template tokens if they occur in contiguous blocks of at least two tokens or are individual special tokens.

\textbf{Step 2: Group template tokens into slots.} The same token may occur at different positions in a chat template. For example, in Qwen3.5-4B, a newline token follows both \texttt{<|im\_start|>user} and \texttt{<|im\_start|>assistant}. To distinguish these positions independently of message content, we define a slot by the template token and its two preceding tokens in the placeholder sequence.

\textbf{Step 3: Select recurring structural slots.} We retain only slots whose three-token window contains at least one special or added token of the tokenizer (e.g., a turn, role, or tool marker). This criterion excludes ordinary text introduced by the chat template, such as default system prompts and tool instructions. We further require each slot to occur in at least 20 sequences within its respective subset of the reference dataset. For Qwen3.5-4B, this procedure yields 13 slots in the Alpaca subset and 38 slots in the Toucan subset.

\textbf{Step 4: Construct the common input subspace.} For each weight matrix to which we apply LoRA, we compute the mean input activation $h_t$ across all occurrences of each retained slot, separately for the two subsets. We then construct an orthonormal basis $P$ from these slot-specific means and the mean input activation across all token positions in the Toucan subset (Equation~\ref{eq:common-directions}). Across the six base models in Section~\ref{sec:setup-tasks}, the dimensionality of this subspace typically ranges from 22 to 52, with lower dimensionalities observed only in a few weight matrices in the first layer. For example, in Qwen3.5-4B, the common input subspace of an MLP gate projection spans only 52 of the 2,560 input dimensions.

\end{document}